\documentclass[runningheads,orivec]{llncs}
\usepackage[T1]{fontenc}
\usepackage{newtxtext}       %
\usepackage[varvw]{newtxmath}       
\allowdisplaybreaks[1] 

\usepackage{graphicx}
\usepackage{xcolor}
\usepackage{tikz}
\usetikzlibrary{arrows.meta,decorations.pathreplacing}
\usepackage{tabularx}
\usepackage{xurl} 
\usepackage{hyperref}
\usepackage{enumerate}
\usepackage{enumitem}
\usepackage{booktabs}

\DeclareMathOperator{\ReLU}{ReLU}

\newcommand{\change}[1]{{{#1}}}

\begin{document}
\title{What is the sparsest neural network that fits the data?}
\titlerunning{What is the sparsest neural network that fits the data?}
%
\author{Changwon Lee\inst{1} \and Jeff Linderoth\inst{2} \and Thiago Serra\inst{3}}
\authorrunning{C. Lee et al.}
%
\institute{Georgia Institute of Technology, Atlanta GA, United States \\
\email{changwon@gatech.edu} \and
University of Wisconsin-Madison, Madison WI, United States \\
\email{linderoth@wisc.edu} \and
University of Iowa, Iowa City IA, United States\\
\email{thiago-serra@uiowa.edu}
}
\maketitle              
\begin{abstract}

How few nonzero paths does a neural network need to interpolate a given training sample, and how can we certify that no sparser network exists? 
For single-hidden-layer ReLU networks with bounded weights, we formulate this problem as a mixed-integer linear program (MILP). 
Exploiting the positive homogeneity of ReLU, we show that output weights can be restricted to signs while preserving every path product. 
For training samples containing targets of both signs, we exploit hidden-neuron permutation symmetry to reduce the $2^K$ possible output-sign patterns of a network with $K$ hidden neurons to $K-1$ subproblems. Further symmetry breaking within each subproblem allows us to strengthen valid inequalities for the formulation.

Across 230 instances derived from training samples of 10 observations of 23 binary classification tasks, our enhanced formulation certifies optimality on 169 instances within 900 CPU seconds, \change{compared with 79 and 7 for the baselines MILP and MINLP}. For networks with ten hidden neurons, the number of instances solved to proven optimality \change{more than doubles, from 31} to 77. On training samples fit by both methods, our networks use approximately half as many nonzero paths as those obtained by $\ell^1$-regularized gradient training.  Despite their sparsity, our networks achieve a mean test accuracy of 76.2\% at both widths considered, compared with 72.4\% and 74.8\% for the best-performing gradient method.

\keywords{MILP \and Interpolation \and ReLU \and Sparsity \and Symmetry breaking.}
\end{abstract}

\section{Introduction}

\emph{What neural network is big enough to fit the data?} 
The conventional answer to this question has more to do with how we train neural networks than with what they are capable of representing.  
Neural networks are generally trained by solving unconstrained optimization problems using first-order methods, where the objective function is known as the \emph{loss function} and the optimization algorithm is typically a variant of \emph{gradient descent}.
While an appealing aspect of this approach is that gradient descent is cheap, 
reaching a good solution is generally easier if the neural network has more parameters than necessary~\cite{li2018landscape,ruoyu2020landscape,riera2022jumpstart}. 
In other words, the question makes us put algorithm ahead of representation. 

In this paper, we reframe the question to put representation ahead of the algorithm:

\begin{center}
\emph{What is the smallest neural network that fits the data?} 
\end{center}

\emph{Why should this question matter?} 
This particular optimization problem is both practically relevant and computationally challenging: 
similar to what happens when trained neural networks are embedded in mathematical optimization models~\cite{fischetti2018deep,anderson2020strong,tsay2021partition,huchette2026polyhedral},  
the formulation of the network interpolation problem---and of network training in general---naturally leads to a model that is nonlinear because of the activation functions of neurons. 
These nonlinearities can be circumvented with binary decision variables if the neurons have piecewise-linear activation functions~\cite{vielma2010pwl}, 
which means that a Mixed-Integer Linear Programming~(MILP) formulation is applicable for activations such as the popular Rectified Linear Unit~(ReLU)~\cite{nair2010relu,glorot2011deep,lecun2015deep}. 
While there are some subtleties and challenges specific to minimizing parameter count, 
which merit further study of this problem in its own right, its close relationship with other discrete optimization problems related to neural networks~\cite{cheng2017maximum,serra2018bounding,grimstad2019relu,toroicarte2019training,serra2020lossless,fajemisin2024constraint,fang2026constraint} suggests that contributions to this problem may also advance our understanding of how to solve those.

\emph{But doesn't this question lead to training neural networks to memorize the data rather than to finding generalizable patterns?} 
Not necessarily. 
In classic machine learning, 
\emph{interpolation} is indeed regarded as being in tension with \emph{generalization}: 
performance on test data may degrade if 
we fit the model too closely to the training data, 
a phenomenon known as \emph{overfitting}.
However, \emph{interpolation} need not mean \emph{memorization}, in which the model reproduces the training data without learning a generalizable pattern;
memorization is only one particular instance of interpolation.
In modern machine learning, 
that tension finds a broader resolution with the \emph{double-descent curve}~\cite{belkin2019reconciling}: 
small models fall under the \emph{underparameterized regime} of classic machine learning,  
in which test performance first improves with capacity but then worsens as capacity nears the \emph{interpolation threshold}; 
whereas large models fall under the \emph{overparameterized regime}, in which test performance improves again past that threshold: the training data can now be interpolated in many ways, 
with convergence to models that generalize better being typically induced by extra terms in the loss function---known as \emph{regularization}---to induce desirable traits.

We posit that minimizing the number of parameters for memorization can be a plausible form of implicit regularization,
much as the general inability to train models to optimality has often been seen as a blessing in disguise, because suboptimality may act as implicit regularization~\cite{dietterich1995overfitting}.
We anticipate at least two objections to approaching neural network training in this way: 
(1) reducing the number of parameters to a global minimum can be a difficult optimization problem; and 
(2) interpolating noisy data can hurt generalization. 
One possible resolution to both is to work with a set of training data 
that is small enough to be curated yet large enough to be representative. 
While this may not be viable in general, 
it does provide an opportunity for neural networks to be satisfactorily applied to simpler tasks.

The two main contributions of this paper are aligned with those objections and their proposed resolution. In a nutshell, they consist of answering the following questions:
\begin{itemize}
\item How can we formulate and solve the sparsest neural network interpolation problem?
\item Does training with minimum parameter count favor memorization or generalization?
\end{itemize}

\section{Related Work}

This work has been inspired by Nakhleh and Nowak~\cite{nakhleh2025global}, 
who have shown that, for single-hidden-layer ReLU networks subject to a perfect fit, the sparsest neural networks are global optima of a nonconvex yet almost-everywhere differentiable training objective function: 
the sum of $\ell^p$ path quasinorms, provided that $p$ is sufficiently small.
Their result is restricted to single-hidden-layer networks because sparsifying paths and weights are equivalent in such a setting. 
What makes it particularly useful is that it breaks away from directly using the $\ell^0$ pseudo-norm, which is not differentiable at zero and thus not convenient for gradient descent. 
They also provided a heuristic implementation based on combining a conventional loss function with regularization through $\ell^p$ path quasinorms, which produces sparser networks.
Moving to the unconstrained version allows the use of gradient descent for training, but the resulting solution is understandably not always a global optimum with respect to the loss function---and neither with respect to the regularization term.

By extending this exploration towards a method for obtaining provably sparsest networks, 
our work relates more broadly to a rich stream of work on training to global optimality. 
That line of work spans classification trees~\cite{bertsimas2007crio,bertsimas2017oct,verwer2017trees,verhaeghe2020trees,gunluk2021trees,carrizosa2021survey,demirovic2022murtree,alston2022trees,aghaei2025trees}, decision diagrams~\cite{hu2022diagrams,florio2023diagrams}, 
decision rules~\cite{dash2018rules,lawless2023rules}, 
Hopfield networks~\cite{rosenhahn2022hopfield}, 
and also feedforward neural networks. 
In neural networks, most of the work has been concentrated on cases that are more amenable to discrete optimization, 
such as  binarized networks~\cite{toroicarte2019training,kurtz2021binarized,patil2022mixedinteger,aspman2023training}  
and quantized ReLU networks with integer-valued~\cite{thorbjarnarson2023optimal,bernardelli2025multiobjective} or discretized coefficients~\cite{patil2022mixedinteger}; 
with one exception being Bienstock et al.'s column generation approach~\cite{bienstock2023principled}. 
However, 
our work differs from the literature in two ways: 
(1) we focus on directly minimizing the number of nonzero paths instead of training to a global optimum of a conventional loss function, such as in optimal classification; and  
(2) we focus on neural networks with a single hidden layer to circumvent the need to formulate training as a nonlinear optimization model instead of resorting to binarized networks or quantized coefficients.

Besides the activation function, nonlinearity in our problem also arises because the parameters are decision variables, 
so the outputs of hidden neurons are multiplied by the weights of the following layer.
We describe in Section~\ref{sec:milp-reformulations} how we can still use a linear formulation if there is only one hidden layer. 
While both Nakhleh and Nowak's~\cite{nakhleh2025global} and our approach are restricted in this same way, 
Leshno et al.~\cite{leshno1993multilayer} have shown that a single hidden layer can approximate continuous functions on a compact domain to arbitrary precision if that layer has enough neurons.

As a byproduct, for certain tasks, much sparser neural networks may be sufficiently small by design for their inference mechanisms to be easily understood---a desirable trait often denoted as \emph{interpretability}~\cite{doshivelez2017rigorous,lipton2018mythos,rudin2019stop}.

\setlength{\abovedisplayskip}{6pt plus 2pt minus 3pt}
\setlength{\belowdisplayskip}{\abovedisplayskip}
\setlength{\textfloatsep}{12pt plus 2pt minus 2pt}

\section{Problem Definition}

We study single-hidden-layer feedforward ReLU networks with scalar outputs, seeking to minimize the number of nonzero paths\footnote{A \emph{path} runs from an input (or the
bias) through a hidden neuron to the output; it is \emph{nonzero} if the product of its
two weights is nonzero.}
while fitting the training data exactly.

\subsection{Single-Hidden-Layer Neural Network}

\begin{figure}
\centering
\resizebox{0.7\textwidth}{!}{
\begingroup
\definecolor{architectureBlue}{RGB}{166,201,236}
\definecolor{architecturePeach}{RGB}{223,167,138}
\definecolor{architectureRed}{RGB}{192,4,0}
\definecolor{architectureLabelBlue}{RGB}{24,112,192}
\definecolor{architectureGray}{RGB}{127,127,127}
\begin{tikzpicture}[
  font=\fontsize{11}{13}\selectfont,
  neuron/.style={circle, minimum size=1.24cm, inner sep=0pt, outer sep=0pt},
  input neuron/.style={neuron, fill=architectureBlue},
  hidden neuron/.style={neuron, fill=architecturePeach},
  connection/.style={draw=architectureGray, line width=.7pt,
    -{Stealth[length=1.8mm,width=1.2mm]}},
  weight/.style={text=architectureRed, fill=white, inner sep=1pt,
    sloped, midway},
  heading/.style={align=center, inner sep=0pt},
  sample brace/.style={decorate, decoration={brace, amplitude=8mm},
    line width=.7pt}
]
  \node[input neuron] (x0) at (0,3.54) {$1$};
  \foreach \index/\height in {1/1.94,2/.34,i/-1.66,d/-3.66}
    \node[input neuron] (x\index) at (0,\height) {$x_{\index}$};
  \foreach \index/\height in {1/3.42,2/1.53,k/-.86,K/-3.26}
    \node[hidden neuron] (h\index) at (4.86,\height) {$h_{\index}$};
  \node[input neuron] (y) at (9.72,-.06) {$y$};

  \foreach \source in {0,1,2,i,d}
    \foreach \target in {1,2,k,K}
      \draw[connection] (x\source.east) -- (h\target.west);
  \foreach \index in {1,2,k,K}
    \draw[connection] (h\index.east) -- (y.west);

  \path (x0.east) -- node[weight] {$w_{01}$} (h1.west);
  \path (x0.east) -- node[weight,pos=.17] {$w_{0k}$} (hk.west);
  \path (x1.east) -- node[weight] {$w_{11}$} (h1.west);
  \path (x1.east) -- node[weight,pos=.32] {$w_{12}$} (h2.west);
  \path (x2.east) -- node[weight,pos=.68] {$w_{21}$} (h1.west);
  \path (xi.east) -- node[weight,pos=.76] {$w_{ik}$} (hk.west);
  \path (xd.east) -- node[weight,pos=.28] {$w_{dk}$} (hk.west);
  \path (xi.east) -- node[weight,pos=.67] {$w_{iK}$} (hK.west);
  \path (xd.east) -- node[weight] {$w_{dK}$} (hK.west);
  \foreach \index in {1,2,k,K}
    \path (h\index.east) -- node[weight] {$v_{\index}$} (y.west);

  \node at (0,-.66) {$\vdots$};
  \node at (0,-2.66) {$\vdots$};
  \node at (4.86,.10) {$\vdots$};
  \node at (4.86,-2.28) {$\vdots$};

  \node[heading,text=architectureLabelBlue] at (0,4.89) {Input\\Layer};
  \node[heading,text=architectureRed] at (4.86,4.89) {Hidden\\Layer};
  \node[heading,text=architectureLabelBlue] at (9.72,4.89) {Output\\Layer};
  \node[heading,text=architectureRed] at (2.43,-4.40) {Input\\Weight};
  \node[heading,text=architectureRed] at (7.29,-4.40) {Output\\Weight};

  \draw[sample brace] (-.77,-3.66) -- (-.77,1.94);
  \node[text=architectureLabelBlue] at (-2.05,-.86) {$x^n$};
  \draw[sample brace] (10.52,.56) -- (10.52,-.68);
  \node[text=architectureLabelBlue] at (11.76,-.06) {$y^n$};
\end{tikzpicture}%
\endgroup}
\Description{Blue input nodes connect through gray weighted arrows to peach hidden nodes with red bias labels. The hidden nodes connect to a single blue output node. Red labels identify input and output weights; braces identify the input sample and its scalar output.}
\caption{Single-hidden-layer feedforward ReLU network with $d$ inputs, $K$ hidden neurons, and a scalar output.} 
\label{fig:architecture}
\end{figure}
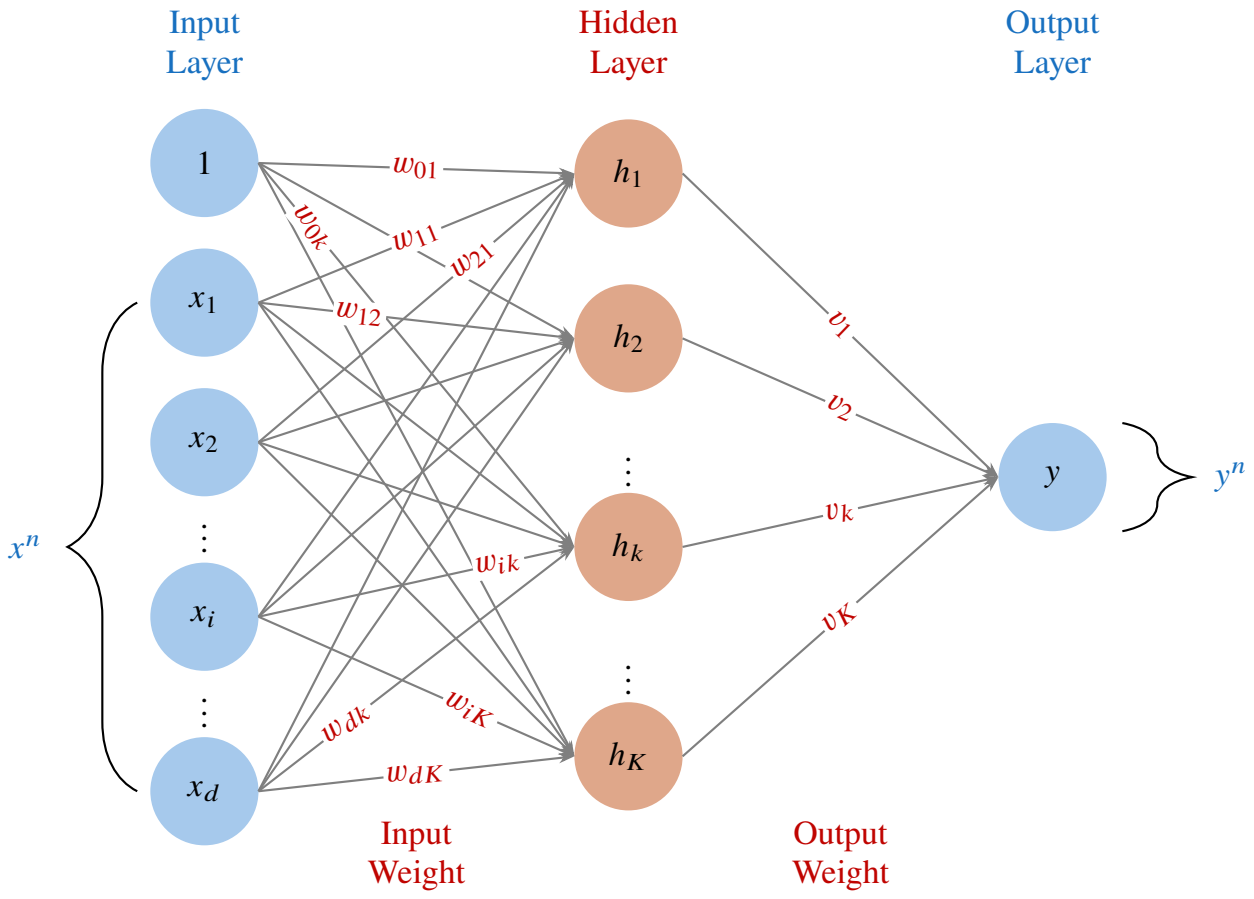

Consider a neural network with $d$ inputs, $K$ hidden neurons, and one output, expressing the function
\begin{equation}
  f_\theta(\mathbf{\tilde{x}})=\sum_{k=1}^K v_k\ReLU(\mathbf{\tilde{w}}_k^\top\mathbf{\tilde{x}}+b_k),
  \qquad \ReLU(a)=\max\{0,a\}.
  \label{eq:network}
\end{equation}
\noindent
The parameter vector $\theta= [\mathbf{\tilde{W}}, \mathbf{v}, \mathbf{b}]$ collects all input weights $w_{ik}$, output weights $v_k$, and biases $b_k$.  The training data $(\mathbf{\tilde{x}}^n,y^n)$, $n=1,\ldots,N$, are fixed, and we require $f_\theta(\mathbf{\tilde{x}}^n)=y^n$.  
We assume that the training sample contains both a strictly negative and a strictly positive target, $\min_n y^n<0<\max_n y^n$.  We incorporate the bias into the incoming weight vector by defining the augmented input $x=(1,\mathbf{\tilde{x}})$ and weight vector $w_k = (w_{0k}, \mathbf{\tilde{w}}_k)$, where $w_{0k} = b_k$.  Figure~\ref{fig:architecture} is a graphical depiction of our network.

Following Nakhleh and Nowak~\cite{nakhleh2025global}, we define the sparsity of a network as the total number of nonzero paths from inputs to the output.
Given $N$ training samples $\{(\mathbf{\tilde{x}}^n, y^n)\}_{n=1}^{N}$ with $\mathbf{\tilde{x}}^n \in \mathbb{R}^d$
and $y^n \in \mathbb{R}$, we seek parameters $\theta$ that fit the data exactly while minimizing the total number of nonzero paths:
\begin{subequations}
\label{eq:problem}
\begin{align}
  \min_{\boldsymbol{\theta}} \quad
  & \sum_{k=1}^K \left| \left\{ i \in \{0,\ldots,d\} : v_k w_{ik} \neq 0 \right\} \right| \label{eq:obj} \\
  \text{s.t.} \quad
  & f_\theta(\mathbf{\tilde{x}}^n) = y^n \qquad \forall\,n=1,\ldots,N. \label{eq:fit}
\end{align}
\end{subequations}

\subsection{Mixed-Integer Nonlinear Programming}

The most natural way to directly formulate problem~\ref{eq:problem} is a mixed-integer nonlinear program (MINLP) that encodes ReLU activations with binary variables as proposed by ~\cite{fischetti2018deep}.
In this formulation, in addition to the real-valued decision variables $w_{ik}$ and $v_k$ we introduce the following decision variables:
\begin{itemize}
\item $p_k^n, q_k^n \geq 0 \ \forall k \in [K], n \in [N]$, to represent the positive and negative parts of the pre-activation of neuron $k$ on input sample $n$; 
\item $z_k^n \in \{0,1\} \ \forall k \in [K], n \in [N]$, to indicate whether neuron $k$ is active for input sample $n$; and 
\item $t_{ik} \in \{0,1\} \ \forall i\in \{0,\ldots,d\}, k\in[K]$, to indicate path from coordinate $i$ through neuron $k$ is selected \change{(with weight $w_{ik} v_k$)}. 
\end{itemize}

A set has a mixed-binary linear formulation only if it can be expressed
as a finite union of polyhedra with a common recession cone
(see~\cite[Proposition~11.2]{vielma2015formulation}). 
The unrestricted ReLU graph fails this condition, so we bound each neuron's pre-activation through
finite bounds on its incoming weights and bias. Finite bounds on $w_{ik}$
and $v_k$ can be derived in several ways.  By projecting observations onto a line while maintaining sufficient separation between projected points, then representing a piecewise-linear interpolant of the projected observations using $N$ ReLU neurons, one can prove the following proposition.

\begin{proposition}[Finite bounds for exact interpolation]
\label{prop:finite-weight-bounds}
Let $d\ge1$, $N\ge2$, and $K\ge N$. Suppose the observations satisfy
\[
  \mathbf{\tilde{x}}^n\in[-R,R]^d,\qquad |y^n|\le L,\qquad
  \|\mathbf{\tilde{x}}^n-\mathbf{\tilde{x}}^{n'}\|_\infty\ge\Delta
  \quad(n\ne n'),
\]
where $R>0$, $L\ge0$, and $0<\Delta\le2R$. Define
$B=4LN(N-1)/\Delta$. There exists a network of the
form~\eqref{eq:network} interpolating all observations with
\begin{equation}
  \begin{aligned}
    |w_{ik}|&\le B &&(i\in[d],\ k\in[K]),\\
    |w_{0k}|&\le dRB &&(k\in[K]),\\
    v_k&\in\{-1,+1\} &&(k\in[K]).
  \end{aligned}
  \label{eq:weight-bounds}
\end{equation}
\end{proposition}

We can use the weight bounds to derive a bound $M_k^n$ on node $k$'s pre-activation for sample $n$:
\[
  \left|\sum_{i=0}^{d}x_i^n w_{ik}\right|
  \le |w_{0k}|+\sum_{i=1}^{d}|\tilde{x}_i^n|\,|w_{ik}|
  \le B\left(dR+\|\mathbf{\tilde{x}}^n\|_1\right)
  \le2dRB.
\]

Proposition 1 establishes the existence of a bounded interpolant under the stated assumptions. The bounds required to guarantee the existence of a sparsest interpolant may be considerably larger. 
\footnote{\change{Cramer's rule and Hadamard's inequality also bound the coefficients of a sparsest solution, but these bounds are typically too large to be useful in practice.}}
In our computational study, we impose fixed parameter bounds and establish optimality with respect to the resulting bounded problem.

With these definitions, we can write a MINLP formulation to minimize the network's path-sparsity.  For notational convenience in our formulation, the set $\mathcal{B}$ gathers the bounds and (binary) domains of our decision variables, so $(w,v,p,q,z,t) \in \mathcal{B}$ means that $|w_{ik}| \leq \overline{w}_{ik}$, $|v_k| \leq \overline{v}_k$, $p_k^n, q_k^n \ge 0$, $z_k^n, t_{ik} \in \{0,1\}$ for all $i\in \{0,\ldots,d\}$, $k\in[K]$, and $n\in[N]$. 

\begin{subequations}
\label{eq:minlp1}
\begin{align}
  \min_{(\textcolor{red}{w,v,p,q,z,t}) \in \mathcal{B}}  \quad
    & \sum_{i=0}^{d}\sum_{k=1}^{K} \textcolor{red}{t_{ik}}
      \label{eq:minlp1-obj} \tag{MINLP}\\[4pt]
  \text{s.t.} \quad
    & \sum_{i=0}^{d} \textcolor{black}{x_i^n} \textcolor{red}{w_{ik}} = \textcolor{red}{p_k^n} - \textcolor{red}{q_k^n}
      && \forall\,n\in[N],k\in[K] \label{eq:minlp1-split} \\
    & \textcolor{red}{p_k^n} \le M_k^n \textcolor{red}{z_k^n},\quad \textcolor{red}{q_k^n} \le M_k^n(1 - \textcolor{red}{z_k^n})
      && \forall\,n\in[N],k\in[K] \label{eq:minlp1-bigM} \\
    & \sum_{k=1}^{K} \textcolor{red}{p_k^n}\,\textcolor{red}{v_k} = \textcolor{black}{y^n}
      && \forall\,n\in [N] \label{eq:minlp1-fit} \\
    & -\overline{w}_{ik}\overline{v}_k\,\textcolor{red}{t_{ik}} \le \textcolor{red}{w_{ik}}\textcolor{red}{v_k} \le \overline{w}_{ik} \overline{v}_k \textcolor{red}{t_{ik}} 
      && \forall \,i\in \{0, \ldots ,d\}, k\in[K]. \label{eq:minlp1-ind}
\end{align}
\end{subequations}

Equations~\eqref{eq:minlp1-split} split the pre-activation of neuron $k$ for input $n$ into positive and negative parts, and inequalities~\eqref{eq:minlp1-bigM} ensure that at most one of the two parts is positive.   Equations~\eqref{eq:minlp1-fit} force the network output to exactly match the sampled output for each sample $n$.  Finally, inequalities~\eqref{eq:minlp1-ind} ensure that the binary variable $t_{ik} = 1$ when the path weight $w_{ik} v_k$ is not zero.  Minimizing the sum of the $t_{ik}$ variables then minimizes the total number of nonzero paths required for our network to exactly interpolate the input data samples.  The data-fitting constraint~\eqref{eq:minlp1-fit} and the path-weight product~\eqref{eq:minlp1-ind} are bilinear functions of our decision variables, so~\eqref{eq:minlp1-obj} is a nonconvex Mixed-Integer Nonlinear Program.

\section{MILP Reformulations}
\label{sec:milp-reformulations}

Both sources of nonlinearity in~\eqref{eq:minlp1-obj} involve the
output weights. We first show how to eliminate these nonlinearities
by restricting the output weights to signs. We then exploit
hidden-neuron symmetry to decompose and strengthen the resulting MILP.

\subsection{Output-Weight Normalization and Linearization}

Proposition~\ref{prop:finite-weight-bounds} constructs an exact interpolant with output weights $v_k \in \{-1,+1\}$. Thus there are finite incoming-weight bounds for which taking $\overline{v}_k=1$ preserves interpolation feasibility. The following simple lemma shows that normalization also preserves path sparsity for every feasible solution of this bounded model.

\begin{lemma}[Output-Weight Normalization]
\label{lem:output-normalization}
Suppose $\overline{v}_k=1$ for every $k\in[K]$. Every feasible solution
$(w,v,p,q,z,t)$ of~\eqref{eq:minlp1} has a feasible counterpart
$(\widehat w,\widehat v,\widehat p,\widehat q,z,t)$ representing the
same function, with
\[
  \widehat v_k\in\{-1,+1\},\qquad
  |\widehat w_{ik}|\le|w_{ik}|,\qquad
  \widehat v_k\widehat w_{ik}=v_kw_{ik}
  \quad(i\in \{0,\ldots,d\},\ k\in[K]).
\]
In particular, the transformation preserves the number of nonzero paths
and the objective value.
\end{lemma}
\begin{proof}

For each neuron $k$, let $\alpha_k=|v_k| \leq 1$. Replace $v_k$ by its sign, taking $+1$ when $v_k=0$, and multiply all incoming weights, including the bias, and the variables $p_k^n, q_k^n$ by $\alpha_k$.  By positive homogeneity of the ReLU function, this transformation preserves the contribution of each neuron to the network output. Moreover,  $\widehat v_k\widehat w_{ik}=v_kw_{ik}$, so every path product is preserved. Since $\alpha_k \leq 1$, all weight and activation bounds remain satisfied, and the original binary variables $z$ and $t$ remain feasible.    \qed
\end{proof}

For notational convenience, we henceforth use $w,v,p,q$ for the normalized variables.  
By Lemma~\ref{lem:output-normalization}, we may restrict the output
weights to signs without changing the optimal value. Since $|v_k|=1$, we may linearize the path-indicator constraints~\eqref{eq:minlp1-ind} from~\eqref{eq:minlp1-obj} to the constraints~\eqref{eq:milp1-ind} below.

To linearize the fitting equations~\eqref{eq:minlp1-fit}, write
$v_k=2v'_k-1$, where $v'_k\in\{0,1\}$, and introduce continuous
variables $r_k^n=v'_kp_k^n$. In each formulation, $\mathcal B$
denotes the bounds and domains of the displayed variables.
We obtain the resulting 0-1 MILP reformulation of~\eqref{eq:minlp1-obj}.
\begin{subequations}
\label{eq:milp1}
\begin{align}
  \min_{\textcolor{red}{(w,v',p,q,z,r,t)} \in \mathcal{B}} \quad
    & \sum_{i=0}^{d}\sum_{k=1}^{K} \textcolor{red}{t_{ik}}
      \label{eq:milp1-obj} \tag{MILP}\\[4pt]
  \text{s.t.} \quad
  & \eqref{eq:minlp1-split}, \eqref{eq:minlp1-bigM} \nonumber \\
    & \sum_{k=1}^{K}\bigl(2\textcolor{red}{r_k^n} - \textcolor{red}{p_k^n}\bigr) = \textcolor{black}{y^n}
      && \forall\,n\in [N] \label{eq:milp1-fit} \\
    & -\overline{w}_{ik}\,\textcolor{red}{t_{ik}} \le \textcolor{red}{w_{ik}} \le \overline{w}_{ik}\,\textcolor{red}{t_{ik}}, 
      && \forall\,i\in \{0,\ldots,d\},k\in[K] \label{eq:milp1-ind}\\
    & 0\le \textcolor{red}{r_k^n} \le M_k^n\textcolor{red}{v_k'}, && \forall\,n\in[N],k\in[K] \label{eq:milp1-mc-1}\\
    & \textcolor{red}{p_k^n} - M_k^n(1-\textcolor{red}{v_k'})\le \textcolor{red}{r_k^n} \le \textcolor{red}{p_k^n}
      && \forall\,n\in[N],k\in[K]. \label{eq:milp1-mc-2}
\end{align}
\end{subequations}

If $v'_k=0$, \eqref{eq:milp1-mc-1} forces $r_k^n=0$.  If $v'_k=1$, \eqref{eq:milp1-mc-2} forces $r_k^n=p_k^n$.  Thus, \eqref{eq:milp1-fit} enforces
\eqref{eq:minlp1-fit} exactly.

\subsection{Valid Inequalities}
 We can improve the lower bound obtained from the linear programming relaxation of~\eqref{eq:milp1-obj} by adding valid inequalities derived from logical implications.  Let $s_k = \sum_{i=0}^d t_{ik}$ denote the number of selected incoming coefficients for neuron $k$.   If $s_k=0$, all incoming weights vanish, so $p_k^n=q_k^n=0$ for every sample.  We may therefore choose $z_k^n=0$ without affecting feasibility or the objective value, allowing us to impose
 \begin{equation}
 \label{eq:thiago-trick}
 s_k \geq z_k^n \qquad \forall k \in [K], n \in [N].
 \end{equation}
Fitting targets of opposite signs requires contributions from
two distinct neurons with opposite output signs. Consequently,
\begin{equation}
  \label{eq:ms-total}
  \sum_{k=1}^K s_k\ge 2.
\end{equation}
We next show how symmetry handling allows us to strengthen both inequalities.

\subsection{Symmetry Handling}
\label{sec:symmetry-handling}

A significant challenge in solving~\ref{eq:milp1-obj} is the symmetric nature of its solution set.  The $K$ hidden neurons have no intrinsic ordering, and permuting the neurons preserves both the function represented by the network and the number of nonzero paths in any solution.  Symmetry in discrete optimization and constraint programming is a well-known phenomenon that can lead to redundant exploration of equivalent solutions \cite{gent2006symmetry,margot2010symmetry}.

Let $\mathcal F$ be the feasible set of~\eqref{eq:milp1-obj}.  The output weight of neuron $k$ is $v_k=2v'_k-1$, where $v'_k\in\{0,1\}$.  We assume that the weight bounds and activation bounds are shared across neurons, so that $\overline w_{ik}=\overline w_i$ and $M_k^n=M^n$ for every $k \in [K]$. We can encode a solution to~\eqref{eq:milp1-obj} as $S=(C_1,\ldots,C_K)$, where \[ C_k=(\mathbf w_k,v'_k,p_k,q_k,z_k,r_k,t_k) \] collects all variables associated with neuron $k$, including its bias weights $w_{0k}$.  The symmetric group $\mathfrak S_K$ acts on $\mathcal F$ by moving the entire block $C_k$ to position $\pi(k)$.
\begin{equation}
  (\pi\cdot S)_k=C_{\pi^{-1}(k)},\qquad k=1,\ldots,K.
  \label{eq:action}
\end{equation}

Since the network output, the left-hand side of each fitting equation, and the
sparsity objective function are sums over neurons, and applying a permutation merely reorders
their summands, we have the following proposition.
\begin{proposition}[Hidden-neuron permutation symmetry]
\label{prop:symmetry}
For every $S\in\mathcal F$ and $\pi\in\mathfrak S_K$, the solution
$\pi\cdot S$ is feasible, represents the same function as $S$ on every
input, and has the same objective value.
\end{proposition}
The \emph{orbit} of $S$ is the set $\mathcal O(S)=\{\pi\cdot S:\pi\in\mathfrak S_K\}$. Each orbit is an equivalence class of solutions under relabeling of the hidden neurons. These classes form the \emph{orbit partition} $\mathcal F/\mathfrak S_K$. Since the objective is constant on each orbit, retaining one or more representatives from every orbit of the orbit partition preserves the optimal value.

In this work, we break the symmetry in two stages while retaining at least one representative solution from each of the feasible region's orbits. First, we enumerate output-sign patterns according to the number of negative output weights.  The enumeration has a significant side benefit of eliminating the need for linearization variables and constraints~\eqref{eq:milp1-mc-1} and~\eqref{eq:milp1-mc-2}.  Second, within each sign group, we order the neurons by their incoming-weight indicators.  We break this permutation symmetry by ordering the columns lexicographically, a standard symmetry-handling technique~\cite{vanDoornmalenHojny2025}.

\paragraph{Output-sign patterns.}
For any solution $S$, let $K^{-}$ denote the number of its negative output weights, and $K^{+}=K-K^{-}$ denote the number of positive output weights.   Since every permutation orbit has a representative with the $K^-$ negative signs first, to solve~\ref{eq:milp1-obj}, it suffices to solve the $K-1$ subproblems $\mathcal{P}(K^-)$, for $1 \leq K^- \leq K-1,$ in which the first $K^-$ output weights are $-1$.  For each subproblem, we define the sign groups $G^- := \{1,\ldots,K^-\}$ and $G^+ := \{K^-+1,\ldots,K\}$.

Solving individual subproblems with fixed output sign-groups has many computational advantages.  First, it reduces the number of symmetric solutions.  Once the sign groups are fixed, the remaining hidden-neuron permutations form the subgroup
$\mathfrak S_{K^{-}}\times\mathfrak S_{K^{+}}$, which permutes the $K^{-}$
negative-sign neurons and the $K^{+}$ positive-sign neurons independently.
A second significant benefit is that once the sign groups are fixed, the nonlinear fitting equations~\eqref{eq:minlp1-fit} become \emph{linear} in the activation variables $p_k$, so the linearization constraints~\eqref{eq:milp1-mc-1} and~\eqref{eq:milp1-mc-2} can be removed.  The fitting constraint for sample $n \in [N]$ from subproblem $\mathcal P(K^-)$ becomes the linear equation
\[
\sum_{k\in G^+}p_k^n-\sum_{k\in G^-}p_k^n=y^n.
\]
A third advantage of fixing the output-sign patterns is that it allows us to disaggregate the valid inequality~\eqref{eq:ms-total} into 
\begin{equation} 
\label{eq:ms-groups}
  \sum_{k\in G^-} s_k \ge 1,\qquad
  \sum_{k\in G^+} s_k \ge 1.
\end{equation}
A final advantage of fixing the output sign patterns is that it allows us to decompose the solution process into $K-1$ independent mixed-integer programs.  These problems could easily be solved in parallel, but for our experiments we solve them sequentially, starting with the most-balanced sign patterns.

\paragraph{Ordering within sign groups.}
Within each sign group, we lexicographically order the incoming-weight indicator vectors using their binary representations~\cite{FrischEtAl2002,SheraliSmith2001}.  
\[
  L_k=\sum_{i=1}^d 2^{i-1}t_{ik},\qquad
  L_k\le L_{k+1}\quad(k\in[K-1]\setminus\{K^-\}).
\]
The bias indicator $t_{0k}$ is excluded from the code. This encoding requires $K-2$ inequalities whose largest coefficient is $2^{d-1}$.  Since $d$ is modest in our computational experiments, we employ this simple encoding of the lexicographical order. Extended formulations of the orbisack provide an alternative with small coefficients~\cite{KaibelLoos2011,HojnyPfetsch2019} and a stronger linear programming relaxation, but these formulations did not make a significant difference in our computational results.

If any code in a group is positive, the last code is positive.
Otherwise, all neurons in the group are tied under the ordering.
Since the group must contribute to the fit, at least one neuron
has a nonzero bias, and we may place such a neuron last.
In either case, we may strengthen~\eqref{eq:ms-groups} to
\begin{equation}
  s_{K^-}\ge1,\qquad s_K\ge1.
  \label{eq:ms-last}
\end{equation}

\paragraph{Balancing empty neurons between sign groups.}

An \emph{empty} neuron (with $s_k=0$) contributes zero to the network output for either choice of its output sign.  By symmetry, we choose the signs of empty neurons to minimize $|K^- - K^+|$, breaking ties in favor of fewer negative signs. 
This convention preserves the minimum sparsity cost over all sign patterns.
Let $\bar K=\lfloor K/2\rfloor$.  Under this convention, if $K^- < \bar K$, then every neuron in $G^+$ must be nonempty.  Similarly, if $K^- > \bar K$, then every neuron in $G^-$ must be nonempty.  If not, an empty neuron in the larger group would
allow us to reduce the imbalance or break the tie in favor of $\bar K$ negative signs.  For a fixed subproblem $\mathcal P(K^-)$, let $\mathcal{R}$ denote the set of neurons required to be nonempty, and define the set 
\begin{equation}
  \mathcal{R}=
  \begin{cases}
    \{K^-\}\cup G^+ & K^-<\bar K,\\
    \{K^-,K\}       & K^-=\bar K,\\
    G^-\cup\{K\}    & K^->\bar K.
  \end{cases}
  \label{eq:ms-positions}
\end{equation}
\change{We use~\eqref{eq:ms-positions} only if the neighboring subproblem closer to $\bar{K}$ did not reach its time limit; otherwise, $\mathcal{R} = \{K^-, K\}$.}
Combining the balancing convention with inequalities~\eqref{eq:thiago-trick} and~\eqref{eq:ms-last} gives the inequalities 
\begin{equation}
  s_k\ge1\quad(k\in\mathcal{R}),\qquad
  s_k\ge z_k^n\quad(k\in[K]\setminus\mathcal{R},\ n\in[N]).
  \label{eq:ms-combined}
\end{equation}
In our implementation, we solve subproblem $\mathcal P(\bar K)$ first.  For $\mathcal P(\bar K)$ \eqref{eq:ms-combined} requires a selection at just two positions, which may help us find a sparse network early.  We use the value of this feasible solution to fathom nodes in the remaining subproblems.  After solving $\mathcal P(\bar K)$ , we proceed
outward in the order $\bar K+1,\bar K-1,\bar K+2,\bar K-2,\ldots$.

Substituting the support count variables $s_k$ and lexicographic code variables $L_k$ gives the following formulation of $\mathcal P(K^-)$ that includes our symmetry-strengthened inequalities.

\begin{subequations}
\label{eq:milp}
\begin{align}
  \min_{\textcolor{red}{(w,p,q,z,t)} \in \mathcal{B}} \quad
    & \sum_{i=0}^{d}\sum_{k=1}^{K} \textcolor{red}{t_{ik}}
      \label{eq:milp-pk-obj} \tag{$\mathcal P(K^-)$}\\[4pt]
  \text{s.t.} & \quad \eqref{eq:minlp1-split}, \quad \eqref{eq:minlp1-bigM}, \quad \eqref{eq:milp1-ind}  \nonumber\\
  &  \sum_{k \in G^+} \textcolor{red}{p_k^n} - \sum_{k \in G^-} \textcolor{red}{p_k^n} = y^n && \forall n\in[N]\\
  & \sum_{i=1}^d 2^{i-1} (\textcolor{red}{t_{ik}} - \textcolor{red}{t_{i,k+1}}) \le 0
       && \forall k \in [K-1] \setminus\{K^-\}\\
  & \sum_{i=0}^d \textcolor{red}{t_{ik}} \ge 1 && \forall k \in \mathcal{R} \label{eq:two_classes_assumed} \\
  & \sum_{i=0}^d \textcolor{red}{t_{ik}} \ge \textcolor{red}{z_k^n} && \forall n \in [N],\ k \in [K] \setminus \mathcal{R}.
\end{align}
\end{subequations}


\section{Experiments}
\label{sec:experiments}

In this section, we present experiments that show how our reformulations affect the time to certify a sparsest interpolant.  We then compare the resulting networks with those trained by gradient methods in terms of path count and out-of-sample accuracy on binary classification tasks.

\subsection{Experimental Setup}

\paragraph{Instances.}
Our 23 binary classification tasks consist of 20 from the UCI Machine Learning Repository~\cite{kellyUCI} and 3 generated with scikit-learn~\cite{pedregosa2011sklearn}.  We removed identifiers and features with missing values, encoded categorical features with binary indicators, and retained tasks with at most 20 inputs.  
The resulting tasks contain between 16 and 19,020 observations and between 2 and 18 input features. We treat the two prediction targets of Acute Inflammations, the four experimental conditions of Balloons, and the three MONK problems as separate classification tasks.  We mapped output labels to $\{-1,+1\}$ and scaled input features to $[-1,1]$ using their full-dataset minima and maxima.  Characteristics of the datasets used for our experiments can be seen in the code repository.

For each task we drew five training samples, each consisting of $N=10$
rows selected uniformly without replacement.  \change{We rejected draws that
assigned
conflicting labels to identical inputs. For samples containing a single class, we omit constraints~\eqref{eq:two_classes_assumed} from eMILP---in that case, the optimal solution is a single path.}  All methods used the same 115 samples at both of our experimental network widths ($K=5$ and $K=10$).

\paragraph{Methods.}
We tested the MINLP, its MILP reformulation, and the MILP enhanced
with valid inequalities and symmetry handling (eMILP).  
For these methods, we used bounds of $|w_{0k}| \leq 100$ for the bias weights and $|w_{ik}| \leq 10$ for all other weights.

We also tested five gradient-based methods (GD) from~\cite{nakhleh2025global} that optimize an $\ell^p$ proximal sparsification loss \change{while adapting their
experiments~\cite[Appendix A.3.2]{nakhleh2025global}:}
\[
  \mathcal{L}(\theta) \;=\; \mathrm{MSE}(f_\theta, y)
  \;+\; \lambda \sum_{k=1}^K \sum_{i=0}^d |v_k\,w_{ik}|^p.
\]
\change{Hence, we  similarly} fixed the learning rate at $\gamma=0.01$ and the regularization coefficient at $\lambda = 0.005$ for all regularized gradient-based methods.   Note that the GD methods may \emph{not} enforce the exact interpolation constraint~\eqref{eq:fit} for every value of $\lambda$ and $p$.
We tested one ``plain'' GD ($\lambda = 0$), with no consideration of sparsity.  The other four GD methods added the reweighted $\ell^p$ penalty with exponents
$p\in\{1,0.7,0.4,0.1\}$.  All gradient methods used Adam with \change{one} random initialization. Beginning at epoch six, the regularized methods applied a reweighted soft-thresholding operation to the path products, followed by a rescaling of the incoming and outgoing weights.  We evaluated training accuracy and sparsity every 100 epochs and retained the iterate with \change{the fewest nonzero paths among those fitting the training sample, or else with the highest training accuracy, ties broken by fewer paths. GD stopped at the computational budget or after $\max\{3e, e + 30\,000\}$ epochs, where $e$ is the epoch of the retained iterate.}
 
\paragraph{Computational budget.}
Each method was given a computational budget of 900 CPU seconds per instance on one thread of an Intel Core Ultra 7 165H.  Gurobi~14.0.0 was used for solving all discrete optimization problems, and PyTorch~2.15.0 was used for GD.  The eMILP approach requires solving subproblem $\mathcal{P}(K^-)$, for $K^- \in [K-1]$, so the computational budget was split between the subproblems.   
We processed the $K-1$ sign-pattern subproblems sequentially, beginning with the most balanced pattern and seeking only improvements over the incumbent solution. Unused time was redistributed among the remaining subproblems in proportion to their nominal time allocations.  We did not revisit subproblems that reached their time limits. Consequently, eMILP could terminate before exhausting its computational budget with a positive optimality gap.
 We certified optimality only when every subproblem had been solved to optimality, proved infeasible, or excluded from improving the incumbent by a valid bound.
Additional details, including nominal time allocations for eMILP, can be found in the code repository.
All code and results are available at \url{https://github.com/changwon22/sparsest-neural-network}.

\paragraph{Evaluation.}
When measuring the sparsity of the computed solution, we count each path with $|v_k w_{ik}|> 10^{-6}$, including biases ($i=0$).  The mixed-integer models require exact interpolation ($f_\theta(\tilde{\mathbf{x}}^n)=y^n$) within the weight bounds, so we counted the instance as \emph{fit} if the method found a feasible solution.  The GD methods do not require exact interpolation, so we counted the instance as having fit the training sample if $y^n f_\theta(\tilde{\mathbf{x}}^n)>0$ on all ten training rows.  For all methods, when measuring out-of-sample accuracy, we used the same sign test $y^n f_\theta(\tilde{\mathbf{x}}^n)>0$. 
\change{Accuracy differences below $10^{-6}$ counted as ties.}

\subsection{Model Comparison}

\begin{figure}[htbp]
  \centering
  \includegraphics[width=\textwidth]{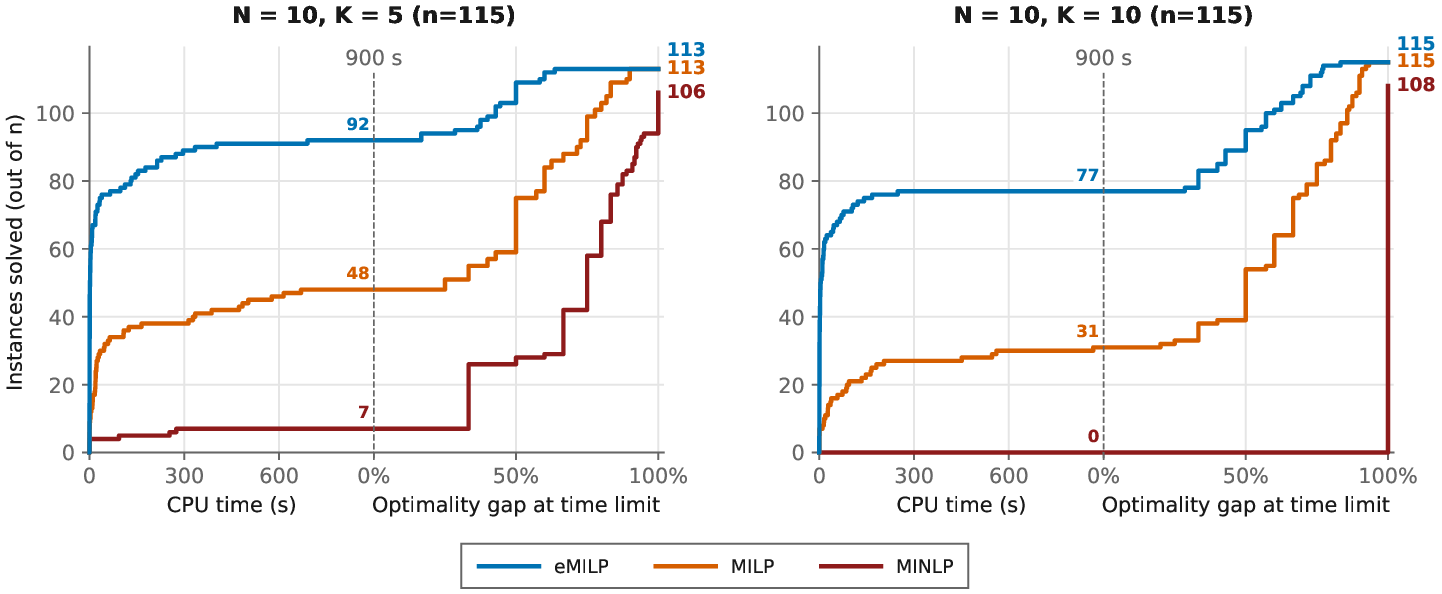}
  \caption{Performance profiles of the three formulations for
$K=5$ (left) and $K=10$ (right). Each profile shows the
number of instances solved to proven optimality as a function
of CPU time, followed by the distribution of optimality
gaps among the remaining instances.}
  \label{fig:profiles}
\end{figure}

\paragraph{Solution Time and Quality.} Figure~\ref{fig:profiles} compares the three formulations
over two joined ranges: the time needed to prove optimality and, for runs
that reach the limit, the optimality gap
$(\mathit{UB} - \mathit{LB})/\mathit{UB}$. Here $\mathit{UB}$ is the
number of nonzero paths of the best solution found and $\mathit{LB}$ is
the best lower bound at the limit. Runs without a solution are not counted.
The profiles show that both MILP methods significantly outperform the naive MINLP formulation.  
eMILP proves optimality on 92 instances for $K = 5$ and 77 for $K = 10$.
\change{MILP does so on 48 and 31 instances, and MINLP on 7 and 0.} The advantage of eMILP
becomes more pronounced as $K$ grows. For the instances that reach the time
limit, eMILP also ends with smaller optimality gaps, \change{while for $K = 10$ both
find a solution on every instance within the time limit.}

\begin{figure}[p]
  \centering
  \includegraphics[width=\textwidth]{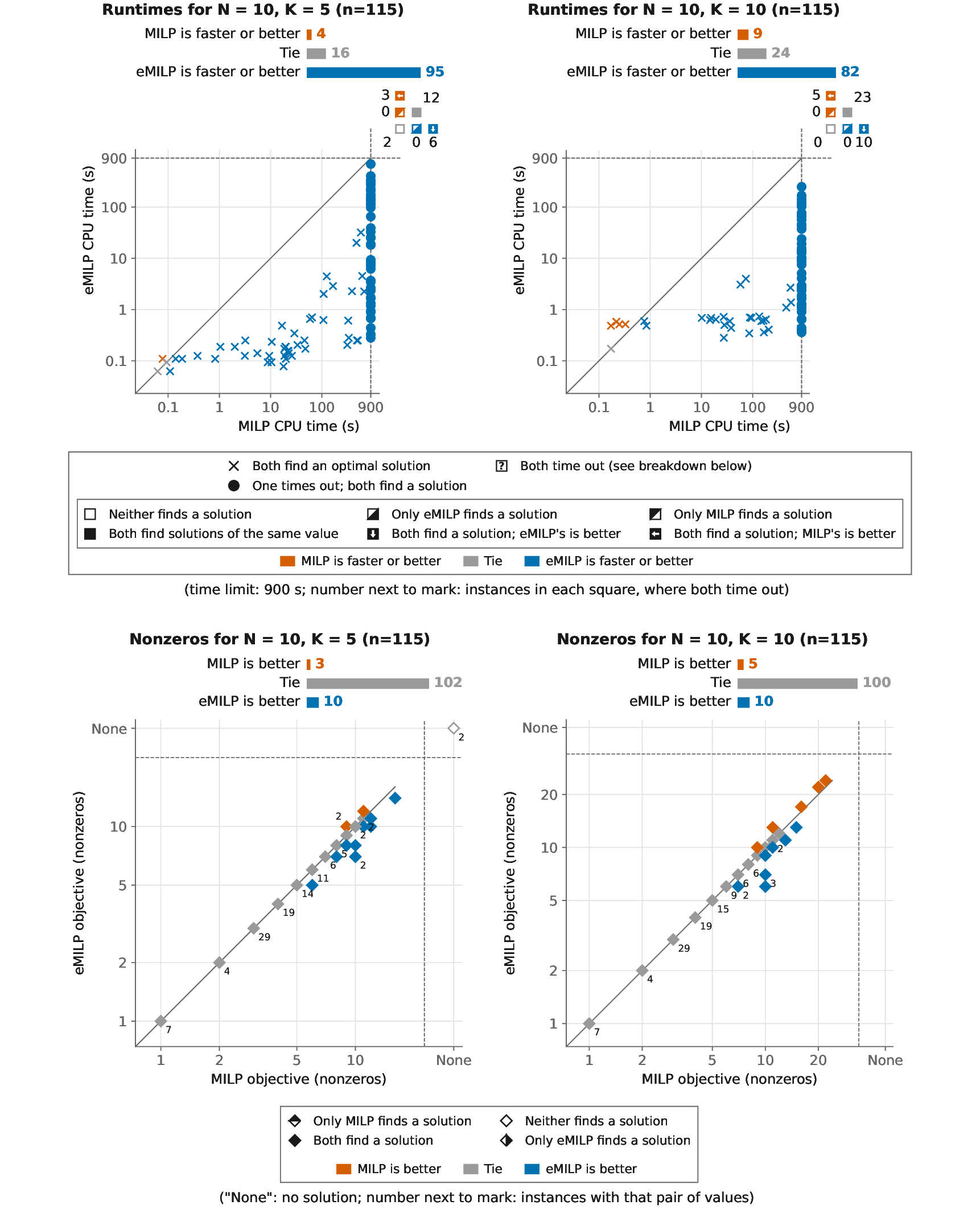}
  \caption{Instance-by-instance comparison of MILP and eMILP
for 115 instances at each network width. The upper panels
compare computational times and the lower panels compare
solution values.}
  \label{fig:scatter}
\end{figure}

Figure~\ref{fig:scatter} shows a more in-depth comparison of the solution time and solution values obtained by the MILP and eMILP methods.  eMILP is almost always faster, except for instances that take less than one second to solve by both methods.  The time difference is often quite pronounced.  In addition, even for instances in which the time limit is reached, 
\change{the two methods usually find solutions of the same size, and eMILP finds the sparser one more often than MILP.}

\paragraph{Classification.}
Table~\ref{tab:emilp-vs-gd} illustrates the out-of-sample classification behavior for the different methods.  In the table, \emph{Only} counts fits missed by eMILP\footnote{GD requires only correct signs for declaring exact fit.} and \emph{Opt.} counts optima proved under each method's bounds.  
We average path counts over the $n$ joint fits and test accuracy over the $n$ samples eMILP fit for which the method returned a network. \emph{Match} counts fits matching a certified eMILP path count, and \emph{Fewer} counts joint fits using fewer paths than eMILP. (Parentheses restrict this count to proven eMILP optima). 

Across 230 instances, \change{eMILP and MILP both found 228 fits, 
but eMILP proved optimality more than twice as often (169 versus 79). 
MINLP found 214 fits and proved optimality only seven times.}

\begin{table}[htpb]
\centering
\caption{Classification results for 115 training samples per width $K$
(five samples of size $N=10$ from each of 23 classification tasks).
Each run had a budget of 900 CPU seconds.}
\label{tab:emilp-vs-gd}
\small
\setlength{\tabcolsep}{2pt}
\begin{tabular*}{\linewidth}{@{\extracolsep{\fill}}rl*{11}{r}@{}}
\toprule
 & & \multicolumn{3}{c}{Training}
   & \multicolumn{3}{c}{Mean nonzero paths}
   & \multicolumn{3}{c}{Mean test accuracy}
   & \multicolumn{2}{c@{}}{vs.\ eMILP} \\
\cmidrule(lr){3-5}\cmidrule(lr){6-8}\cmidrule(lr){9-11}\cmidrule(l){12-13}
$K$ & Method & Fit & Only & Opt. & $n$ & Method & eMILP & $n$ & Method & eMILP & Match & Fewer \\
\midrule
 5 & eMILP      & 113 & -- & 92 & 113 &  5.0 &  -- & 113 & 0.762 &    -- & -- &    -- \\
  & \change{MINLP} & 106 & 0 & 7 & 106 & 5.6 & 4.7 & 106 & 0.768 & 0.774 & 80 & 1 (0) \\
 & \change{MILP} & 113 & 0 & 48 & 113 & 5.2 & 5.0 & 113 & 0.753 & 0.762 & 87 & 3 (0) \\
\addlinespace[2pt]
   & Plain GD   &  83 &  0 & -- &  83 & 38.0 & 4.5 & 113 & 0.724 & 0.762 &  0 & 0 (0) \\
   & GD $p=1$   &  85 &  2 & -- &  83 &  9.0 & 4.4 & 113 & 0.703 & 0.762 & 15 & 1 (1) \\
   & GD $p=0.7$ &  81 &  1 & -- &  80 &  7.3 & 4.3 & 113 & 0.692 & 0.762 & 18 & 1 (1) \\
   & GD $p=0.4$ &  70 &  0 & -- &  70 &  6.3 & 4.1 & 113 & 0.685 & 0.762 & 16 & 1 (0) \\
   & GD $p=0.1$ &  69 &  0 & -- &  69 &  7.0 & 4.0 & 113 & 0.679 & 0.762 &  9 & 1 (0) \\
\midrule
10 & eMILP      & 115 & -- & 77 & 115 &  5.3 &  -- & 115 & 0.762 &    -- & -- &    -- \\
    & \change{MINLP} & 108 & 0 & 0 & 108 & 6.7 & 4.7 & 108 & 0.768 & 0.775 & 63 & 0 (0) \\
 & \change{MILP} & 115 & 0 & 31 & 115 & 5.5 & 5.3 & 115 & 0.751 & 0.762 & 76 & 5 (0) \\

\addlinespace[2pt]
   & Plain GD   & 103 &  0 & -- & 103 & 75.4 & 5.0 & 115 & 0.748 & 0.762 &  0 & 0 (0) \\
   & GD $p=1$   & 105 &  0 & -- & 105 & 10.2 & 5.1 & 115 & 0.731 & 0.762 &  7 & 1 (0) \\
   & GD $p=0.7$ & 102 &  0 & -- & 102 &  8.3 & 4.8 & 115 & 0.745 & 0.762 & 16 & 2 (0) \\
   & GD $p=0.4$ &  98 &  0 & -- &  98 &  7.9 & 4.6 & 115 & 0.742 & 0.762 & 15 & 3 (1) \\
   & GD $p=0.1$ &  98 &  0 & -- &  98 &  8.6 & 4.8 & 115 & 0.736 & 0.762 &  8 & 4 (1) \\
\bottomrule
\end{tabular*}
\end{table}

Among the gradient methods, GD with $p=1$ fit the most samples at both
widths. On the samples it fit in common with eMILP, it used about twice
as many paths on average (9.0 versus 4.4 at $K=5$ and 10.2 versus 5.1
at $K=10$). Plain GD had the highest mean test accuracy among the gradient
methods (72.4\% and 74.8\%, respectively). On the same samples at each
width, eMILP averaged 76.2\%.

\begin{figure}[tbp]
  \centering
  \includegraphics[width=\textwidth]{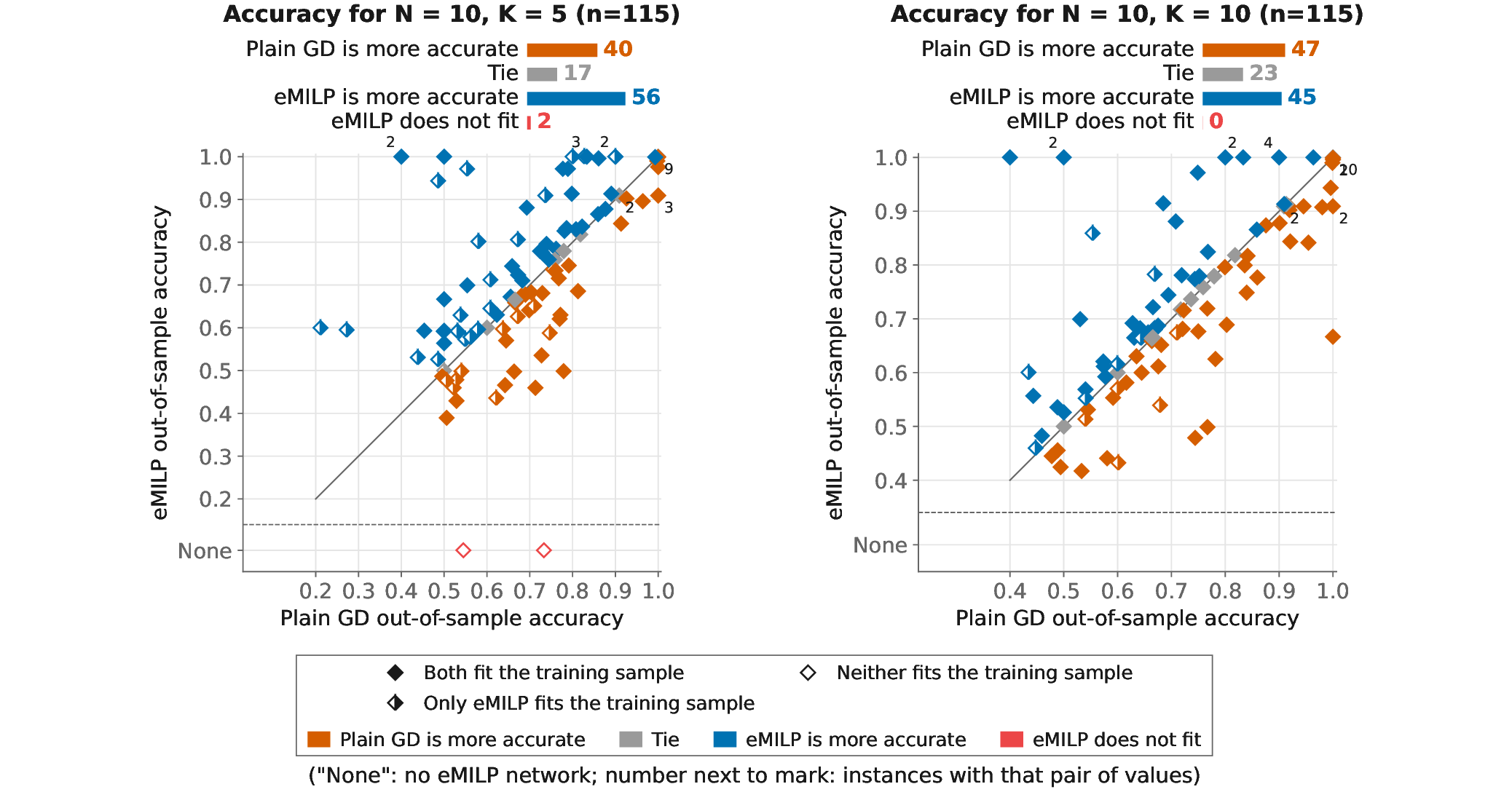}
  \caption{Instance-by-instance comparison of the out-of-sample accuracy of
    the networks trained by plain GD and by eMILP, for $K=5$ (left) and
    $K=10$ (right).}
  \label{fig:scatter-plaingd-accuracy}
\end{figure}

Figure~\ref{fig:scatter-plaingd-accuracy} compares eMILP and plain GD
instance by instance. At $K=5$, \change{eMILP is more accurate on 56 instances and
plain GD on 40, with 17 ties.} At $K=10$, plain GD is more accurate slightly
more often \change{(47 versus 45, with 23 ties),} yet eMILP still has the higher mean
accuracy. Hence, the instances on which eMILP is more accurate are won by
wider margins.

\section{Conclusion}

In this paper, we flipped a key question of neural network training to put representation ahead of the algorithm: instead of asking how large a network must be to fit the data, we asked for the sparsest (single-hidden-layer ReLU) network that interpolates it.

From an optimization perspective, we showed that this challenging nonlinear problem can be linearly formulated in our setting and decomposes gracefully once the network's structure and symmetries are exploited. Normalizing output weights and decomposing the model across output-sign patterns eliminate its bilinearities altogether, while breaking hidden-neuron permutation symmetry and adding valid inequalities speed up solve time. Whereas the direct nonlinear formulation \change{proved optimality on only 7 of 230 benchmark instances,} ours certified optimality on 169.

From a machine learning perspective, our experiments indicate that minimizing parameter count under exact interpolation behaves more like implicit regularization than harmful memorization. Across our benchmarks, the resulting networks achieved comparable---and on average slightly favorable---out-of-sample accuracy relative to gradient-based training, while using roughly half as many nonzero parameters as the sparsification heuristic based on regularization and far fewer than unregularized training.

Ultimately, flipping the question pays off by exposing how much excess capacity conventional training leaves behind and showing that exact optimization can uncover far more compact models without sacrificing generalization. At the same time, this approach remains limited to small models due to computational cost and the potential for noisy data. These limitations open up several avenues for future work: relaxing exact interpolation to an almost-perfect fit; scaling further through additional developments atop our approach as well as entirely different approaches; addressing the bound on the largest parameter values that allow fitting the data used for training; and exploring how interpretable these sparsest neural networks become.

%
%
\bibliographystyle{splncs04}
\bibliography{cpaior_references}

\end{document}